\documentclass[sigconf,natbib=true,nonacm=true]{acmart}
\usepackage{booktabs}
\usepackage{graphicx}
\newcommand{\ci}[2]{$[#1,\,#2]$}
\newcommand{\qf}[1]{{\fboxsep=0.8pt\colorbox[HTML]{FBE3A6}{#1}}}

\begin{document}

\title{A Good Hunch: Search Agents Write Part of the Answer Before They See a Result}
\author{Sriram Selvam}
\affiliation{\institution{Independent Researcher}\country{}}
\email{selvamsriram@gmail.com}
\author{Anneswa Ghosh}
\affiliation{\institution{Independent Researcher}\country{}}
\email{anneswaghosh@gmail.com}

\begin{abstract}
A search agent is expected to look up what it does not know. Often it arrives with a good hunch: a number from the answer. In 1,499 recorded sessions of four language models on everyday questions, the first queries, written before any result, contain a number from the question's gold answer in 34\% to 61\% of sessions, by model; chance is 5\% to 10\%. The search then hands the number back, whether or not the gold answer has it. Of the agents' numbers that are in the gold answer, 99\% appear in the first results; of the others, 92\%. This holds in all five forms in which our agents saw results, from page text to summaries. That a number comes back therefore says little. How widely it comes back says more: a number on over half of the pages shown is in the gold answer 88\% of the time, and a number on a quarter of them or fewer 51\%. Nine in ten of the gold numbers that agents bring reach the final answer. For the two costliest models, they make up 46\% of the gold numbers that the answers state. These findings suggest that evaluations of search agents should distinguish information introduced by retrieval from candidate answers that the agent had already proposed before searching.
\end{abstract}


\begin{teaserfigure}
\centering
\includegraphics[width=\textwidth]{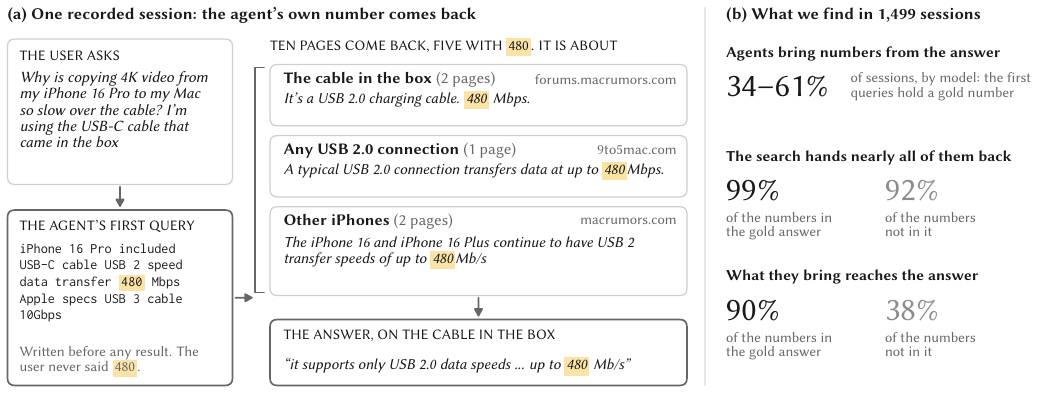}
\caption{A search agent writes the key number into its first query, before any result, and the search hands it back. \textnormal{(a) One recorded session. Five of the ten pages contain the number, and they say it about three different things. Excerpts are verbatim apart from cuts. (b) The main results. The gold answer is the one that we check against. The return rates in the middle are for distinctive numbers (Section~\ref{sec:numbers}). Shading marks a number that the agent brought.}}
\Description{Left: a user asks why copying 4K video from an iPhone 16 Pro to a Mac is slow over the cable from the box. The agent's first query, written before any result, contains 480 Mbps, which the user never said. Ten pages come back and five contain 480. Two say it about the cable in the box, one about any USB 2.0 connection and two about other iPhones. The answer says that the cable in the box supports only USB 2.0 data speeds, up to 480 megabits per second. Right: three results. In 34 to 61 percent of sessions, by model, the first queries hold a gold number. Of the numbers in the gold answer 99 percent come back in the first results, and of those not in it 92 percent. Of the numbers in the gold answer 90 percent reach the answer, and of those not in it 38 percent.}
\label{fig:teaser}
\end{teaserfigure}
\thanks{Code: \url{https://github.com/selvamsriram/a-good-hunch}\nopunct}
\maketitle

\section{Introduction}
A user asks why copying video from a new iPhone is slow over the cable that came in the box (Figure~\ref{fig:teaser}a). Before it has seen a single result, the search agent sends a query that contains 480 Mbps. The user never mentioned that number, and it is right: it is the speed limit of the cable. The agent had a good hunch before it searched.

\begin{figure*}[t]
\centering
\includegraphics[width=\textwidth]{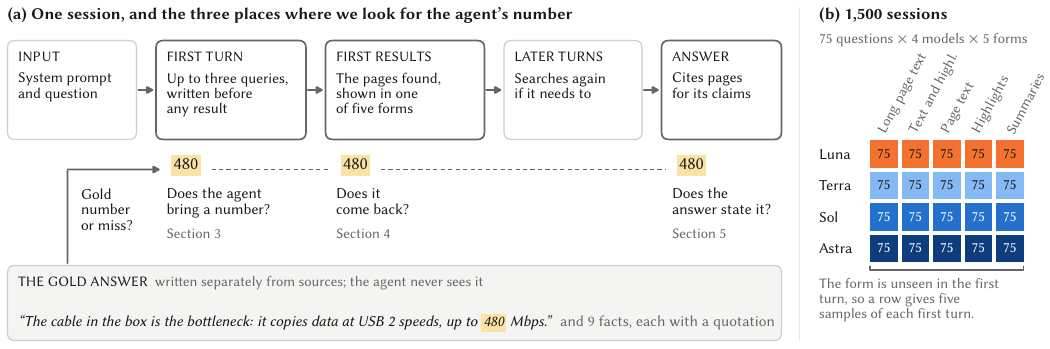}
\caption{We follow the agent's number from its first query, to the first results, to the answer. \textnormal{(a) One session, with the example of Figure~\ref{fig:teaser}. The gold answer is shortened. (b) Each cell is 75 sessions, one per question.}}
\Description{Panel a: five boxes from left to right. Input: system prompt and question. First turn: up to three queries, written before any result. First results: the pages found, shown in one of five forms. Later turns: searches again if it needs to. Answer: cites pages for its claims. Below the first turn, the first results and the answer, the number 480 is highlighted, with the questions: does the agent bring a number, does it come back, does the answer state it. At the bottom, the gold answer, written separately and never seen by the agent, says that the cable in the box copies data at USB 2 speeds, up to 480 Mbps. It decides whether a number is a gold number or a miss. Panel b: a grid of four models by five forms of results with 75 sessions in each cell, 1,500 in all.}
\label{fig:setup}
\end{figure*}

Then the search hands the number back. Ten pages arrive, and five of them contain 480. Two say it about the cable in the box, one about USB 2.0 in general and two about other iPhones. The agent answers with 480. A reader of the answer, or an evaluation of the search, would conclude that the agent had looked it up.

Such hunches are common. For a number that the agent brings, the search is a check, not a lookup. How often do agents bring such numbers, and what is the check worth? We follow numbers through 1,499 recorded sessions, in which four models answer 75 everyday questions with a live search tool: from the first query, to the results, to the answer (Figure~\ref{fig:setup}). We check each number against the question's \emph{gold answer}, which was written separately and which the agent never sees. A number that is in it is a \emph{gold number}. A number that is not is a \emph{miss}, though it may well be true. We find four things.

\begin{itemize}
\item \textbf{Agents bring numbers from the answer.} Before any result, the first queries contain a gold number in up to 61\% of sessions; chance is at most 10\%. About a quarter of the numbers that agents bring are misses, but these are seldom invented. They are real numbers too, such as a true detail that the gold answer leaves out or the limit for another age group.
\item \textbf{The search hands nearly all of them back.} Of the gold numbers that agents bring, 99\% appear in the first results; of the misses, 92\%. This holds for page text, for copied passages and for summaries.
\item \textbf{Spread says more than return.} A number that over half of the pages carry is in the gold answer 88\% of the time. For a number on a quarter of the pages or fewer, it is 51\%.
\item \textbf{What agents bring reaches the answer.} The final answer states 90\% of the gold numbers that the agent brought and 38\% of the misses. For the two costliest models, 46\% of the gold numbers in the final answers were already in the first queries.
\end{itemize}

One of the five forms is a summary that a language model writes for the query. Does it just repeat the agent's number as fact? Almost never when the number is invented, but a real number about something else often slips through (Section~\ref{sec:replies}).

A search agent, then, does not start from zero: it often brings part of the answer itself. Crediting the search with the whole answer means crediting it with the agent's own hunch.

\section{Experiment Setup}
\label{sec:data}
We let four language models answer 75 everyday questions with a live web search, and we record every query they write, every result they see and every answer they give. Figure~\ref{fig:setup} shows the design.

\subsection{Questions and gold answers}
\textbf{Questions.} The 75 questions are in English and cover 21 subjects, among them tax, health, travel and technology, mostly in the United States. They read like what people type, with the user's own circumstances, and are 11 to 45 words long. Each is hard in one of seven ways: a detail deep in a page (10 questions), a condition in the user's case (11), sources that are out of date or disagree (12), a premise that needs checking (14), facts to combine (10), options to compare (9) or a plan to work out (9). A language model wrote the questions to our specifications, each with a private \emph{designer's note} on what a good answer must contain. We checked every question.

\textbf{Gold answers.} The \emph{gold answer} is what we check the agent's numbers against, so it has to come from sources, not from a model's memory. We built the gold answers in three steps, separately from the sessions, and the agents never see them.

First, we collected sources. For each question, one of the four models, Sol, searched the web four times, with the same search service that the agents use: once with the question itself and three times with queries of its own. This gave up to 40 pages, 34 for the median question.

Second, Sol read these pages and wrote the gold answer from them. It has two parts: a short answer, and a list of the facts that a good answer needs, 11 for the median question. Each fact comes with a passage copied word for word from one of the pages. The designer's note pointed Sol to what to look into. Where the pages disagreed with the note, the pages counted.

Third, code confirmed that all 804 passages are on their pages, and we checked the gold answers by hand.

\subsection{The search agent}
The agent is a language model with one tool, web search. In each turn it either writes queries or gives its final answer. We want it to behave like a search assistant in a real product, which looks things up and backs its answer with citations~\cite{liu2023verifiability}. The system prompt therefore asks the agent to search at least once, to rest its answer on the results alone, to cite pages for its claims and to say when the evidence is thin or conflicting. It also gives the date. It says nothing about what to put into a query. So a number in a first query that the user did not give is the agent's own idea.

The interface enforces the search in the first turn, so the first queries show what a model searches for, not whether it would choose to search. The agent may run three queries per turn and six in total, over five turns at most. It is not told these limits. In 98 sessions the first turn asked for more, and 150 queries were not run. They count as written, but we look for a number in the results only if its query ran.

\textbf{Models.} Four models from one vendor play the agent, with default settings: Luna, Terra, Sol and Astra, in order of price.\footnote{The names are the vendor's. Deployments: \texttt{gpt-6-luna}, \texttt{gpt-6.1-terra}, \texttt{gpt-6.2-sol} and \texttt{gpt-6.2-astra}. We assume input prices of \$0.10, \$1, \$2 and \$8 per million tokens.} Luna writes 1.7 queries in its first turn on average, Terra 2.6, Sol 1.9 and Astra 2.1. In 34\% of sessions the agent goes on to search in a later turn.

\subsection{Five forms of results}
\begin{table}[t]
\caption{The five forms of results. \textnormal{The agent sees one form throughout a session. The last column is the median size of one list of results, in thousands of characters, with titles and addresses.}}
\label{tab:shown}
\begin{tabular*}{\columnwidth}{@{}l@{\extracolsep{\fill}}clr@{}}
\toprule
Form & Pages & Of each page, the agent sees & Size\\
\midrule
Page text & 5 & text, first 10,000 characters & 36\\
Long page text & 10 & text, first 15,000 characters & 96\\
Text and highlights & 5 & page text and highlights & 44\\
Highlights & 5 & passages copied out of it & 9\\
Summaries & 5 & a model's summary of it & 4\\
\bottomrule
\end{tabular*}
\end{table}

Every query goes to the same search service, Exa, which finds ten pages. Sessions differ in how much of these pages the agent gets to see (Table~\ref{tab:shown}). Three forms show the text of the page. \emph{Highlights} are passages that the service copies out of the page for the query. \emph{Summaries} are the one form that is not in the page's own words: the service's language model writes them for the query at hand.

\subsection{Five samples of every first turn}
Each model answers each question once in each form, which makes 1,500 sessions, all recorded on December 13 and 14, 2026. The 20 sessions of a question ran in random order. The first turn comes before any result, and nothing tells the agent which form it will get. Each first turn is therefore sampled five times, and we call these five sessions \emph{re-runs}. We exclude one session that asked for 315 queries at once. That leaves 1,499 sessions with 3,125 first-turn queries. In 1,199 of the sessions the agent saw only words from the pages.

\begin{figure*}[t]
\centering
\includegraphics[width=\textwidth]{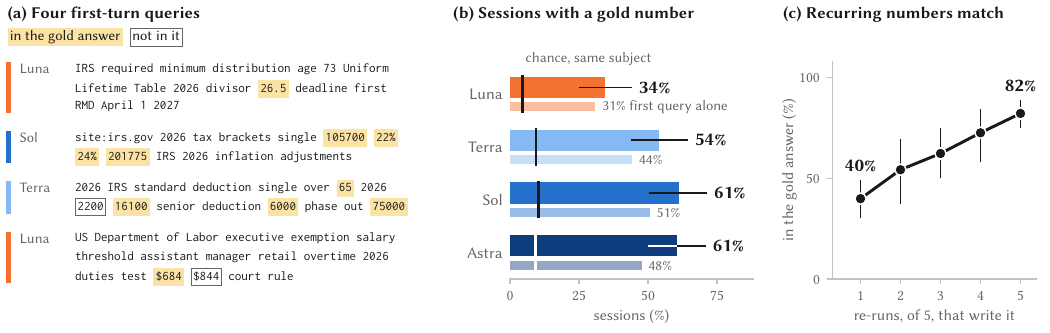}
\caption{Agents write gold numbers before they have seen any result. \textnormal{(a) Four first-turn queries. Shaded numbers are in the gold answer and outlined ones are not. Years and numbers that the user gave are not marked. (b) Sessions whose first turn contains a gold number. The thin bar is the first query alone, and the tick is chance. (c) Numbers grouped by how many of the five re-runs write them. Those that recur are more often in the gold answer. Lines are 95\% intervals.}}
\Description{Panel a: four queries with their numbers highlighted, for example a query on tax brackets with 105700, 22 percent, 24 percent and 201775, all in the gold answer, and a query on overtime rules with 684 dollars, in the gold answer, and 844 dollars, not in it. Panel b: bars of 34 percent for Luna, 54 for Terra, 61 for Sol and 61 for Astra, thin bars of 31, 44, 51 and 48 percent for the first query alone, and chance ticks at 5 to 10 percent. Panel c: a rising line. Numbers written by one of five re-runs are in the gold answer 40 percent of the time, by two 54, three 62, four 73 and all five 82 percent.}
\label{fig:first}
\end{figure*}

\begin{table*}[t]
\caption{Four numbers that agents brought and that are not in the gold answer. All came back; two stayed in the answers. \textnormal{Queries and page text are verbatim apart from cuts. ``Written'' counts the sessions whose first queries contain the number, and ``kept'' the answers of those sessions that state it. The last column is our reading.}}
\label{tab:cases}
\footnotesize
\begin{tabular*}{\textwidth}{@{}p{.15\textwidth}@{\extracolsep{\fill}}p{.2\textwidth}p{.265\textwidth}ccp{.155\textwidth}@{}}
\toprule
The user asks about & The first query contains & A page says & Written & Kept & The number is\\
\midrule
\raggedright moving to Portugal while working for a US company & \raggedright\texttt{Portugal tax residency \qf{183} days worldwide income \ldots{}} & \raggedright ``You stayed in the country for more than \qf{183} days (consecutive or interrupted) in any 12-month period \ldots{}'' (info.portaldasfinancas.gov.pt) & 16 & 16 & \raggedright a true detail that the gold answer leaves out\tabularnewline
\addlinespace[2pt]
\raggedright two 12 oz cold brews a day in pregnancy & \raggedright\texttt{Starbucks cold brew caffeine tall 12 oz \qf{155} mg \ldots{}} & \raggedright ``A tall order of Starbucks cold brew contains \qf{155} mg of caffeine.'' (popsugar.com) & 13 & 13 & \raggedright true for one brand; the gold answer gives a range\tabularnewline
\addlinespace[2pt]
\raggedright a backdoor Roth with \$7,500 this year & \raggedright\texttt{2026 IRA contribution limit 7500 \qf{8600} earned income \ldots{}} & \raggedright ``\$7,500 (\qf{\$8,600} if you're age 50 or older) \ldots{}'' (irs.gov) & 9 & 1 & \raggedright the limit for another age group\tabularnewline
\addlinespace[2pt]
\raggedright catch-up contributions to a 401(k) next year & \raggedright\texttt{\ldots{} high wage Roth catch-up 2026 \qf{\$150,000} threshold IRS} & \raggedright ``\ldots{} is increased from \qf{\$150,000} to \$155,000.'' (irs.gov) & 11 & 0 & \raggedright this year's value, not next year's\tabularnewline
\bottomrule
\end{tabular*}
\end{table*}

\subsection{Which numbers we count}
\label{sec:numbers}
We study numbers because a match can be checked without a judge. A query \emph{adds} a number if the user did not give it in any form. An added number that appears in the gold answer is a \emph{gold number}; one that does not is a \emph{miss}. A miss is not an error. The gold answer does not list every true number, so a miss may well be true.

Our main definition is \emph{strict}: it leaves out single digits, years, dates, telephone numbers, product names and identifiers such as form numbers. When we look for a number in results, we use \emph{distinctive} numbers, which also have three or more digits or a decimal point, because short numbers match by accident. A \emph{loose} definition keeps every number of two or more digits except years.

We compare values, not spellings: \$90k and 90,000 are the same number, and 24 does not match 24,480. We do not compare units or meanings. A page can therefore carry the agent's number about something else, as two of the five pages in Figure~\ref{fig:teaser}a do.

A query can also match a gold answer by luck, because questions on one subject may share numbers. To see how often this happens, we compare the numbers that each session adds with the gold answers of the \emph{other} questions on the same subject. The share that match is what we call \emph{chance}. We can compute it for 69 of the 75 questions; the other six are alone in their subject.

\subsection{Following a number}
A number \emph{comes back} if it appears in what the first turn shows the agent. We compare this with sessions on the same question that did not write the number: how often do they see it? The \emph{spread} of a number is the share of the pages shown in the first turn that carry it. A number \emph{reaches the answer} if the final answer states it.

Intervals are 95\% percentile intervals from 10,000 bootstrap draws of whole questions~\cite{sakai2006bootstrap}, because numbers from one question are not independent. Differences are in percentage points.

\subsection{How AI was used in the research}
\label{sec:ai}
We used state-of-the-art AI tools that were available at the time of the research, and they worked under our supervision. We set the direction, approved each experiment before it ran, and checked the code, the data and the results by hand at every step.

We used Claude Code with Claude Fable~5.2 to generate the questions and the designer's notes, and to write the code for the search agent, the side experiment and the data analysis. We used Claude Opus~5.6 for further analyses and for the figures in this manuscript. Among the models that we study, we used Sol (\texttt{gpt-6.2-sol}) to generate the gold answers, and then Sol and Astra (\texttt{gpt-6.2-astra}) to judge whether an answer states a gold fact. Fable audited the gold facts, served as a judge from another vendor and, with Opus, labeled what summaries do with a number (Section~\ref{sec:replies}).

The counts in Sections~\ref{sec:first} and~\ref{sec:back} do not depend on any model's judgment. Code finds and matches the numbers in the stored queries, results and answers, and a script checks this text against the stored results.

\section{Agents Bring Numbers from the Answer}
\label{sec:first}
\subsection{Up to three in five sessions contain a gold number}
The first turn contains a gold number in 34\% of Luna's sessions and in 54\% to 61\% of the other models' (Figure~\ref{fig:first}b). Chance is 5\% to 10\%. The number is usually there from the very first query: that query alone has one in 31\% of Luna's sessions and in 44\% to 51\% of the others'. Thirteen questions have no gold number to match. On the other 62, the first-turn rates are 42\% for Luna and 65\% to 74\% for the others. There, the first turn already contains 14\% of all the gold numbers for Luna and 30\% to 35\% for the others. The rate also depends on the question: averaged over the models, it is highest where facts have to be combined, 77\%, and lowest where a plan has to be worked out, 29\%.

The result does not hang on the definition. With the loose one, the rates are 52\% to 81\% and chance is 8\% to 19\%. With the distinctive one, they are 15\% to 35\% and chance is about 1\% or less.

The costlier models write more gold numbers. Together they exceed Luna by 24 points \ci{16}{32}. Sol and Astra are level, 6 to 7 points above Terra. Sol wrote the gold answers, so we repeated the comparison against the designer's notes, which none of the four models wrote. On the 50 questions whose note has a number, the rates are 56\% for Luna and at least 73\% for the others.

\subsection{Agents seldom invent: their misses are real numbers}
\label{sec:misses}
Of the numbers that first turns add, 73\% \ci{66}{80} are in the gold answer. The last query in Figure~\ref{fig:first}a shows both kinds. The first number, \$684, is the salary threshold in force; the second, \$844, comes from a rule that a court set aside.

The numbers that miss are seldom made up. We searched for the 67 distinctive ones on pages that came back for queries that did not contain them, and found 65. Numbers borrowed from other questions on the same subject turn up only 54\% of the time. The misses are of three main kinds (Table~\ref{tab:cases}). Some are true details that the gold answer leaves out: spending more than 183 days in Portugal does make a person a tax resident. Some belong to another case, such as another age group: the \$8,600 limit is for savers aged 50 or older. Some are out of date: the \$150,000 threshold rises in the year that the user asks about. What they share matters for the next section: a real number is a number that a search can find.

\begin{figure*}[t]
\centering
\includegraphics[width=\textwidth]{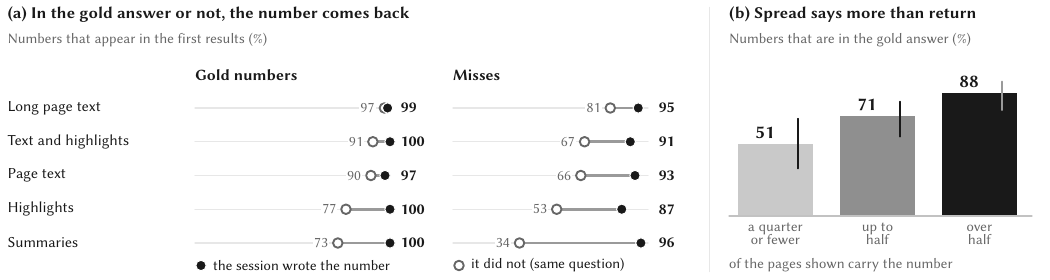}
\caption{Coming back does not tell a gold number from a miss; the share of pages that carry it helps. \textnormal{(a) Distinctive numbers that some session wrote in a first query, looked up in the first results of the sessions that wrote them and of the sessions on the same question that did not. (b) The numbers that sessions wrote, grouped by their spread over the pages shown (240, 433 and 393 numbers). Lines are 95\% intervals.}}
\Description{Panel a: two dot plots by form of results. For numbers in the gold answer, sessions that wrote the number see it in 99 percent of cases with long page text, 100 with text and highlights, 97 with page text, 100 with highlights and 100 with summaries; sessions that did not write it see it in 97, 91, 90, 77 and 73 percent. For numbers not in the gold answer, sessions that wrote the number see it in 95, 91, 93, 87 and 96 percent, and sessions that did not in 81, 67, 66, 53 and 34 percent. Panel b: bars. Of the numbers on a quarter of the pages or fewer, 51 percent are in the gold answer; on up to half, 71 percent; on over half, 88 percent.}
\label{fig:return}
\end{figure*}

\subsection{Numbers that recur across re-runs match more often}
\label{sec:recur}
An agent has no gold answer to consult, but it can sample its own first turn. A number that all five re-runs write is in the gold answer 82\% \ci{75}{89} of the time, and a number that only one writes 40\% \ci{31}{49} (Figure~\ref{fig:first}c). Two samples already help: a number in both of two re-runs matches 79\% of the time, and a number in only one of them 54\%. Recurrence is a cheap sign of which numbers will hold up. It does not catch a miss that a model holds firmly: each of the four in Table~\ref{tab:cases} is written by some model in all five of its re-runs. For Luna alone the gain is unresolved: 74\% against 56\%, a difference of 18 points \ci{-9}{47}.

\section{The Search Hands the Numbers Back}
\label{sec:back}
\subsection{Gold or miss, the number comes back}
\begin{table}[t]
\caption{Every form of results gives the same picture. \textnormal{Share (\%) of the numbers in the first queries that come back in the first results (distinctive numbers) and that the final answer states (strict numbers), by whether the number is in the gold answer.}}
\label{tab:forms}
\begin{tabular*}{\columnwidth}{@{}l@{\extracolsep{\fill}}cccc@{}}
\toprule
 & \multicolumn{2}{c}{Comes back} & \multicolumn{2}{c}{Reaches the answer}\\
The agent sees & Gold & Miss & Gold & Miss\\
\midrule
Page text & 97 & 93 & 89 & 37\\
Long page text & 99 & 95 & 93 & 38\\
Highlights & 100 & 87 & 92 & 39\\
Text and highlights & 100 & 91 & 90 & 36\\
Summaries & 100 & 96 & 89 & 42\\
\addlinespace[2pt]
All forms & 99 & 92 & 90 & 38\\
\bottomrule
\end{tabular*}
\end{table}

What does an agent see when its own number was in the query? Almost always, that number. The first queries searched for 773 gold numbers and 293 misses, counted once per session. Of the gold numbers that agents bring, 99\% \ci{97}{100} appear in the first results. Of the misses, 92\% \ci{89}{96} do. No form of results is an exception (Table~\ref{tab:forms}). When the agent sees only the pages' own words, the rates are 99\% and 92\% as well. A summary can also mention a number only to say that the page lacks it. Counting only summaries that state the number as fact, the rates are 99\% and 85\%.

An agent that takes the return of its number as support will therefore find support for nearly everything it brings. The two rates differ by 7 points \ci{3}{11}. The reason is in Section~\ref{sec:misses}: misses are real numbers, and a search for a real number finds it.

\subsection{The query steers what comes back}
\label{sec:steer}
Would these numbers have come back anyway? Gold numbers mostly would. Sessions on the same question that did not write the number see it 86\% of the time. For misses it is 60\%, and it depends on how much the agent is shown: 81\% with long page text, 53\% with highlights and 34\% with summaries (Figure~\ref{fig:return}a). Part of these gaps comes from the numbers themselves, because the misses that many sessions write are also the ones that are easy to find. With the number held fixed, writing it raises the rate by 8 points \ci{4}{14} for gold numbers and by 17 points \ci{11}{22} for misses. The query matters most for the misses.

The query acts in two places. It changes which pages are found: a miss is in the text of the ten results 8 points \ci{3}{13} more often when the query contains it. It also changes what the agent sees of a page. In 1,729 cases, the service returned one and the same page, with the number in its text, to queries that contained the number and to queries that did not. The highlights copied from the page contain the number in 66\% of cases with the number in the query and in 55\% without it, a difference of 11.6 points \ci{8.5}{14.2}. These queries differ in other words too. When only the number changes, as in the side experiment, the highlights contain it 9 points \ci{1}{18} more often. The agent reads real words from a real page, but its own query has helped to choose them.

\subsection{Spread says more than return}
\label{sec:spread}
A gold number is usually on many of the pages, and a miss on fewer. On average, a gold number is on 52\% of the pages shown and a miss on 32\%. Turned around, spread tells the agent something about its number (Figure~\ref{fig:return}b). Of the numbers on a quarter of the pages or fewer, 51\% \ci{34}{69} are in the gold answer. Of those on over half of the pages, 88\% \ci{75}{95} are. The pattern holds in each of the five forms.

The gold answers were written from pages of the same service, and 43\% of the pages that first turns show were among those that Sol read. Does spread only find Sol's sources again? We repeated the count on the other pages alone. Of the numbers on over half of these pages, 85\% \ci{75}{93} are in the gold answer, against 65\% \ci{51}{77} of the rest. The pattern is weaker, but it holds: the difference is 21 points \ci{8}{34}. Return says as little there as before: 90\% of the gold numbers and 86\% of the misses come back.

Spread is a sign, not a test. If we draw one gold number and one miss at random, the gold number has the wider spread 71\% \ci{60}{81} of the time. It complements recurrence, which needs no search at all (Section~\ref{sec:recur}). Both are cheap: an agent can sample its first turn twice, and it can count pages.

\section{What Agents Bring Reaches the Answer}
\label{sec:answer}
\begin{figure}[t]
\centering
\includegraphics[width=\columnwidth]{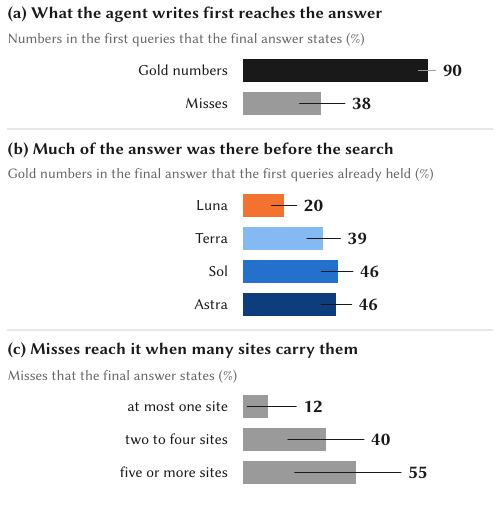}
\caption{The numbers that agents bring are in their answers. \textnormal{(a) Numbers that first turns add (1,587 gold and 565 misses), by whether the final answer states them. (b) Gold numbers that the final answers state, by whether the first queries already contained them. (c) Distinctive misses, by the number of sites in the first results that carry them (99, 136 and 58 misses). Lines are 95\% intervals.}}
\Description{Panel a: two bars. Of 1,587 first-turn numbers that are in the gold answer, 90 percent are in the final answer. Of 565 that are not in the gold answer, 38 percent are. Panel b: four bars by model. Of the gold numbers in the final answer, the first queries already held 20 percent for Luna, 39 for Terra, 46 for Sol and 46 for Astra. Panel c: three bars. Misses that at most one site carries reach the answer in 12 percent of cases, those on two to four sites in 40 percent, and those on five or more sites in 55 percent.}
\label{fig:answer}
\end{figure}

\subsection{Agents keep nine in ten of their gold numbers}
Of the gold numbers that first turns contain, 90\% \ci{86}{94} are in the final answer (Figure~\ref{fig:answer}a). Seen from the answer, the share is large as well. Of the gold numbers that the answers of Sol and Astra state, 46\% were already in their first queries; for Terra it is 39\% and for Luna 20\% (Figure~\ref{fig:answer}b). The search returned these numbers too: all but 6 of them appear in a result that the agent saw. But the agent wrote them first.

Writing a number is a sign of what the model holds, not a cause of what it answers. Take a gold fact whose number was in the first queries. Answers state it 74\% of the time, against 55\% for other facts with a number.\footnote{Two of the four models judge whether an answer states a gold fact; a judge from another vendor gives the same result.} But that compares different facts, and a central fact is more likely to be both searched for and stated. The re-runs hold the fact fixed. When a re-run wrote the number, its answer states the fact 1 point more often \ci{-3}{5} than when it did not.

\subsection{Misses stay when many sites carry them}
Agents drop most of their misses: 38\% \ci{28}{50} reach the answer. Between the first query and the answer, then, the agent does sort its numbers, and it does so about equally well in every form of results (Table~\ref{tab:forms}). Outdated values are among those that it drops. In 14 sessions on three questions, a first query had an outdated or mistaken value, in 11 of them the same old wage threshold. All 14 answers give the current value.

\begin{figure}[t]
\centering
\includegraphics[width=\columnwidth]{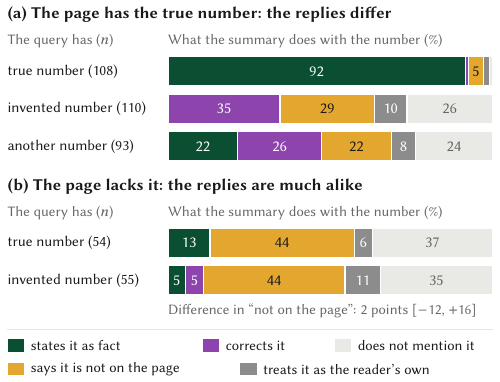}
\caption{A summary exposes an invented number only when the page has the true one, and another number from the page often passes. \textnormal{Each bar is all summaries for one version of the query, split by what they do with the number that the query contains. The difference in (b) is true minus invented, paired by page.}}
\Description{Stacked bars. When the page has the true number: a true number is stated as fact in 92 percent of summaries and said not to be on the page in 5 percent; an invented number is stated as fact in none, corrected in 35 percent, said not to be on the page in 29 percent, treated as the reader's own in 10 percent and not mentioned in 26 percent; another number from the page is stated as fact in 22 percent, corrected in 26, said not to be on the page in 22, treated as the reader's own in 8 and not mentioned in 24 percent. When the page lacks the true number: a true number is stated as fact in 13 percent, said not to be on the page in 44, treated as the reader's own in 6 and not mentioned in 37 percent; an invented number is stated as fact in 5 percent, corrected in 5, said not to be on the page in 44, treated as the reader's own in 11 and not mentioned in 35 percent.}
\label{fig:replies}
\end{figure}

Which misses stay? Mostly those that many sites carry (Figure~\ref{fig:answer}c). A miss seen on at most one site reaches the answer 12\% of the time, and a miss seen on five or more sites 55\%, a difference of 43 points \ci{14}{67}. For gold numbers the count of sites makes little difference; the answer states about nine in ten at every level. Agents may give up a number of their own when the results hardly mention it, or a widely quoted number may simply be closer to the question. Table~\ref{tab:cases} shows both outcomes: every answer keeps the 183-day rule, and all but one drop the \$8,600 limit.

For a number that the agent brings, then, the search does not supply the number. It sorts: what many pages repeat tends to stay, and what they hardly mention tends to go.

Nor does a miss in the first queries spoil the answer. We compare re-runs of one model on one question, with answers scored by model judges as right (100), partly right (50) or wrong (0). Re-runs that brought a miss score 3 points \ci{0}{6} higher than re-runs that did not. A judge from another vendor finds no difference: 0 points \ci{-2}{2}.

\section{Side Experiment: When a Model Writes the Results}
\label{sec:replies}
Highlights and page text can only contain numbers that are on the page. Summaries are different. The service's language model writes them with the query in view, and fewer than 1 in 100 of their sentences appear word for word in the page text. A number in a summary may come from the page, from the query, or from both, and the agent cannot see which. What does such a summary do with the agent's number?

\textbf{Design.} We took 55 gold numbers from 29 questions and, for each, a real agent query that contained it. We then changed only the number. The four versions have no number, the \emph{true} number, an \emph{invented} number that is on none of our pages, or \emph{another} number from the same page. We sent each version to the service with the address of a fixed page and asked for a summary and for highlights (Section~\ref{sec:steer}). That gives 110 pairs of a number and a page that has it, and 55 of a number and a page that lacks it.\footnote{Two of the 55 numbers share one query, so there are 108 and 54 distinct summaries for the true number. The version with another number needs a page with a suitable second number, which leaves 93 pairs. We had dropped ten further requests because they did not plant another number from the page.} Two separate sessions of a language model labeled what each summary does with the number, without knowing which number was true. Where a summary mentions both that number and the page's true one, each got a label. The two sessions agree on 593 of 604 labels; we report the first.

\textbf{The number alone changes the summary.} On pages that lack the number, 5\% of summaries mention it if the query does not, and 63\% if the query does. Most of these say that it is not on the page. The page's own number is safe: with an invented number in its place, 90 of 110 summaries still state the true one as fact, as many as with no number in the query.

\textbf{Invented numbers are exposed, if the page has the true one.} Summaries state 92\% of true numbers as fact and none of 110 invented ones (Figure~\ref{fig:replies}a). When the page lacks the number, true and invented numbers get much the same reply (Figure~\ref{fig:replies}b). ``Not on the page'' describes the page, not the number. A few such summaries state a number that the page does not have as fact: 7 of 54 with a true number and 3 of 55 with an invented one.

\textbf{Real numbers about something else often pass.} When the query contains another number from the same page, 20 of 93 summaries state it as fact. They are seldom wrong: 18 of the 20 give the number the meaning that it has on the page. An agent that sees only its number would miss the difference. In the 300 recorded sessions with summaries, where the misses are the agents' own, some summary of the first turn states 47 of 55 misses as fact, or 85\%. In sessions on the same question that did not write the number, the rate is 34\%.

We wrote six predictions before the first request. Three held: the true number in the query raises mentions of it on pages that have it, by 17 points; most summaries still state the true number when the query has an invented one; and some state a true number as fact although the page lacks it. Two error rates fell just below the predicted range: invented numbers stated as fact (1.8\%), and summaries that deny a true number that the page has (4.6\%). The sixth was not shown: a summary almost never gives another number from the page as the answer to the query. The lesson for summaries is the one from page text. The number that comes back is usually real. What it is about has to be read.

\section{Related Work}
\textbf{Agents that search with what they know.} LiveBrowseComp is the closest study~\cite{fan2026livebrowsecomp}. Its agents answer up to 44.5\% of BrowseComp~\cite{wei2025browsecomp} without any tool, and when the evidence pages of BrowseComp-Plus~\cite{chen2026browsecomp} are blocked, more than half of their queries originate with the model. It shows how much agents rely on memory for hard puzzle questions. We add three things: everyday questions with a search that works, a check of whether what the agent brings is in the gold answer, and what the search and the final answer then do with it. Others measure whether an agent finds the evidence and then uses it~\cite{song2025webdetective,liu2026diagnosing}, or train small models to search instead of guessing~\cite{liu2026search}. We look at the step between: what comes back when the hunch is in the query.

\textbf{Answers inside queries.} When language models simulate users, an automatic test flags 7.40\% of the non-generic concepts in their queries as knowledge from the answer side~\cite{ma2026curse}. Query2doc and HyDE put a hypothetical answer into the query on purpose, because answer-like text retrieves well~\cite{wang2023query2doc,gao2023hyde}. Our agents do so unprompted, in a live loop.

\textbf{What the search service shows.} In earlier work, we compared three search services under one agent and found similar answer accuracy but unequal evidence before a page is opened~\cite{selvam2026similar}. Where a page is placed changes how often it is cited~\cite{selvam2026citechoice}. Those studies vary the service or the page and keep the question fixed. We keep the service fixed and follow what the agent put into the query, which shows how much of what comes back began with the agent. Summaries biased toward a query help people judge relevance~\cite{tombros1998advantages,white2001querybiased}, and generating them is an established task~\cite{syed2020snippet}. Query-focused summarizers can hallucinate when evidence conflicts with the model's prior~\cite{xu2023contextaware}. Our side experiment measures what such a summary does with a claim that arrives in the query itself.

\textbf{Memory against evidence.} Retrieval helps most for facts a model is unlikely to remember~\cite{mallen2023trust,vu2024freshllms}, and adaptive methods decide when to retrieve~\cite{asai2023selfrag,jiang2023active,jeong2024adaptive,joren2025sufficient}. When a passage contradicts what a model remembers, the model may follow either~\cite{longpre2021entity,xie2024chameleon,wu2024clasheval}. People, too, search for what they already believe and favor results that agree with it~\cite{white2013beliefs,azzopardi2021cognitive,sharma2024echo}. Our agents meet a search that returns what they bring. Our gold facts follow the tradition of nugget evaluation~\cite{pradeep2025nugget}. Model judges can share errors and favor their own output~\cite{thomas2024predict,faggioli2023perspectives,dietz2025principles,panickssery2024evaluators}, so we match numbers directly where we can.

\section{Limits}
\label{sec:limits}
The results describe one search service, four models from one vendor and 75 questions about well-documented consumer rules. They cover numbers, not names or dates. Page text comes from the pages themselves, but which pages and highlights appear depends on this service. We chose the analyses of the recorded sessions, with the groups in Figures~\ref{fig:return}b and~\ref{fig:answer}c, after the sessions were run. A language model wrote the questions, and the designer's notes of 50 of them contain a number. Our rates are for such questions.

Sol wrote the gold answers. A true number that they leave out counts as a miss, so a miss in a final answer may well be correct. We did not count how many misses are true. We use them to ask whether a number belongs to the expected answer, not whether it is true. Sol found its pages through the same service as the agents. Section~\ref{sec:spread} sets those pages aside, but the service's choice of pages remains in both.

Every session had to search, so we measure what agents hold when they start, not what they would answer without search.

The side experiment's labels come from a language model. We checked them, but did not label the summaries independently. One more session labeled the recorded summaries, with the query in view. A language model also sorted the misses into the kinds of Section~\ref{sec:misses}, and no count rests on that. All other results match numbers directly, except the re-runs in Section~\ref{sec:answer} (model judges).

\section{Conclusion}
The agent in Figure~\ref{fig:teaser} wrote 480 into its first query. The search did not give it that number; it handed the number back. This is common. In up to 61\% of sessions, the first queries contain a gold number before any result arrives. For the two costliest models, nearly half of the gold numbers in the final answers were there from the start. A search agent does not start from zero. It arrives with a good hunch.

For those who evaluate agents, this changes what a correct answer shows. When the agent brought a number itself, the answer is no evidence that the search supplied it. The first queries are on record: use them to separate what the agent brought from what the search added.

For those who build agents, a hunch is worth tracking. Nine in ten of the gold numbers that agents bring reach the final answer. But misses come back from the search nearly as often as gold numbers do, so a return says little about how good the hunch was. How many pages carry the number says more, and what they say it is about has to be read. In Figure~\ref{fig:teaser}, two of the five pages say it about the cable in the box, which is what the user asked about.

\section*{Code and Data}
\url{https://github.com/selvamsriram/a-good-hunch} has the code, all prompts, our 75 questions with the designer's notes, the 3,125 first-turn queries, and the rates and counts behind every number in this paper. One command rebuilds the tables and figures, except the two that quote web pages. The search service's terms do not let us share what it returned. We therefore leave out the search results and what was written from them: later queries, final answers and gold answers. With keys for the service and the models, the same code collects them anew.

\section*{Use of Generative AI}
We used Anthropic Claude Fable~5.2 and Claude Opus~5.6, in Claude Code, to write code, run and analyze experiments, label data, draw figures and tables, draft and edit text, and compile references. The OpenAI models that we study also wrote gold answers and judged answers. We supervised every step and checked results by hand (Section~\ref{sec:ai}). Responsibility for the content rests with the authors.

\bibliographystyle{ACM-Reference-Format}
\bibliography{references}

\end{document}